# Assessment of VIGIL Care, a Rule-Based Computerized System to Support the Nursing Process: A Randomized Controlled Trial

Authors: Cynthia Abi Khalil[a,b], Antoine Saab[c], Jihane Rahme[c], Mouin Jammal[d], Christelle Kachouh[a], Elizabeth Aoun[a], Akram Redjdal[e], Jean-Baptiste Lamy[f], Brigitte Séroussi[f,g]

[a] Nursing Administration, Lebanese Hospital Geitaoui–UMC, Beirut, Lebanon
[b] Hariri School of Nursing, American University of Beirut, Beirut, Lebanon
[c] Quality and Safety Department, Lebanese Hospital Geitaoui–UMC, Beirut, Lebanon
[d] Department of Internal Medicine, Lebanese Hospital Geitaoui-UMC, Beirut, Lebanon
[e] Univ Gustave Eiffel, Aix-Marseille Univ, LBA, F-13016 Marseille, France
[f] Sorbonne Université, Université Sorbonne Paris Nord, INSERM, LIMICS, Paris, France
[g] AP-HP, Tenon Hospital, Public Health Department, Paris, France

## Abstract

**Background:** Nurses play a central role in ensuring patient safety and quality of care, particularly in intensive care units (ICUs) where clinical complexity, information overload, and workforce shortages challenge clinical decision-making. The Nursing Process (NP) provides a structured framework for delivering evidence-based nursing care, yet accurately formulating nursing diagnoses (NDs) using standardized nursing terminologies remains challenging in routine practice. Nursing Process–Clinical Decision Support Systems (NP-CDSSs) have the potential to support nurses’ diagnostic reasoning throughout the care process. However, evidence of their impact on the accuracy and correctness of NDs, beyond nursing documentation, remains limited, particularly in healthcare settings with low-maturity health information systems.

**Objective:** This study addresses this gap by evaluating VIGIL Care, a rule-based NP-CDSS, with respect to its impact on ND correctness against an expert-defined gold standard, and nurses’ decision-making behaviors in ICU workflows.

**Design:** Randomized controlled trial (RCT) using a sequential group crossover design.

**Setting(s):** A university medical center in Beirut, Lebanon, equipped with a limited Electronic Medical Record

**Participants:** 32 critical care nurses

**Methods:** Thirty-two registered nurses assessed 12 real-world, pseudonymized ICU patient cases using a sequential crossover design, both with and without VIGIL Care support. Consensus-based NDs established by an independent expert panel for each patient case served as the gold standard. The primary outcome was diagnostic correctness, defined as the agreement between nurses’ NDs generated with VIGIL Care support and the expert-defined gold standard. Secondary outcomes encompassed diagnostic sensitivity and specificity, decision-making time, and measures of user–system interaction, namely nurses’ acceptance of VIGIL Care recommendations and the impact of system advice on their diagnostic decisions.

**Results:** Across 2,655 diagnostic decisions, using VIGIL Care significantly increased the proportion of correct NDs from 73% to 87% ($p < 10^{-12}$). Diagnostic specificity improved substantially (+12%), whereas sensitivity increased modestly (+2%). Mean decision-making time initially increased by 1 min 40 s with VIGIL Care but decreased with repeated use, suggesting a potential learning effect. Improvements in diagnostic correctness were consistent across levels of patient severity, nurses’ professional experience, and educational backgrounds. However, when VIGIL Care provided incorrect recommendations, nurses were more likely to make incorrect diagnostic decisions, highlighting a potential risk of automation bias.

**Conclusion:** This study provides evidence that VIGIL Care improves the correctness of NDs in critical care settings with limited digital maturity. By improving diagnostic performance and promoting greater standardization of clinical decisions, VIGIL Care demonstrates the potential of NP-CDSSs to support clinical reasoning beyond documentation. However, nurses’ increased susceptibility to follow VIGIL Care’s incorrect recommendations underscores the risk of automation bias and the need for CDSS designs that promote critical thinking and calibrated reliance on system advice. These findings advance research on NP-CDSSs and advocate the development of evidence-based strategies to integrating clinical decision support within nursing practice.

**Social media abstract:** RCT: 12 real-world clinical cases, 32 ICU nurses, sequential crossover design allowing for 2,655 diagnostic decisions: VIGIL Care NP-CDSS increased nursing diagnosis correctness from 73% to 87%. Watch out for automation bias!

## Article highlights

### What is already known:

- Nurses face substantial challenges in accurately formulating nursing diagnoses (NDs), particularly in ICUs where hundreds of decisions per hour, large volumes of clinical data, and time pressure strain cognitive capacity and increase the risk of errors with potential consequences on patient outcomes.
- Nursing Process–Clinical Decision Support Systems (NP-CDSSs), particularly those aligned with the International Standard for NP-CDSSs, may strengthen nursing decision-making by improving diagnostic accuracy, supporting individualized care planning, and enhancing documentation.

- Most existing studies of NP-CDSSs have primarily evaluated the accuracy and standardization of ND documentation, rather than the correctness of the clinical reasoning underlying diagnostic decisions.

**Knowledge gaps:**

- Comprehensive evaluations of NP-CDSS integration into real-world clinical workflows and their ability to support nurses’ clinical reasoning remain limited, particularly in healthcare settings with low-maturity health information systems.
- High-quality evidence, particularly from randomized controlled trials, is still needed to determine whether NP-CDSSs improve the correctness of NDs, beyond the quality of documentation.

**What this paper adds**

- To our knowledge, this is the first randomized controlled trial to directly compare nurses’ diagnostic performance with and without the support of a NP-CDSS, using a paper-based approach as the control condition, while simultaneously analyzing nurse–system interaction patterns.
- The trial demonstrates that VIGIL Care significantly improves the correctness of NDs. However, when the system provides incorrect recommendations, nurses are more likely to make incorrect decisions, highlighting the risk of overreliance on the computerized system. These findings emphasize the need for robust and reliable algorithms, targeted user training, and interface designs that promote critical appraisal.

# 1- Background

Nurses play a pivotal role in healthcare quality and patient safety through their continuous presence at the bedside of patients and ongoing interactions with the broader healthcare team. They are key contributors to safety checks, timely care coordination, and communication about patient conditions and signs of deterioration (1). Despite heavy workloads, staffing shortages, and the fast-paced, error-prone modern healthcare systems, in which information and technology are constantly evolving, nurses strive to deliver high-quality care (2,3). However, persistent nursing shortages remain one of the greatest threats to healthcare system performance and patient safety (4). The consequences of reduced nursing workforce capacity are profound: it jeopardizes care quality and patient safety, reduces patient satisfaction, and increases the risk of preventable in-hospital deaths (5).

To make structured, evidence-based decision-making, nurses rely on a standardized framework that supports clinical reasoning and promotes consistency in care: the Nursing Process (NP). The NP comprises five steps (assessment, diagnosis, planning, implementation and evaluation), and serves as a cornerstone of nursing practice, by providing a systematic framework for delivering patient-centered care (6), and improving patient and organizational outcomes (7), particularly when standardized nursing languages (SNLs) are used. SNLs provide structured vocabularies for representing nursing concepts and are essential for promoting consistency in nursing documentation, enabling semantic interoperability, and facilitating digital integration. Among these languages, NANDA International (NANDA-I) is one of the most widely used for classifying nursing diagnoses (NDs) (8).

During the assessment step, nurses collect and interpret information about a patient’s health status, including signs, symptoms, etiologies, and risk factors associated with actual or potential health problems. Based on this assessment, they formulate NDs, establish achievable, nursing-sensitive patient outcomes, plan interventions to achieve these outcomes, and evaluate their effectiveness (6).

NDs provide the foundation for selecting appropriate nursing interventions and achieving patient outcomes for which nurses are accountable (6). Accurate NDs require the integration of information from multiple sources, supported by systematic observation and effective communication. Yet this process is far from straightforward. Applying the NP effectively requires both proficiency in SNLs and well-developed clinical decision-making skills (8). Formulating accurate and contextually appropriate NDs can be particularly challenging under time constraints and when nurses must interpret complex, rapidly evolving clinical information. Errors or inaccuracies at this stage may compromise subsequent care planning and intervention selection, ultimately affecting the quality of care delivered (9).

In Intensive Care Units (ICUs), these challenges are exacerbated by time-sensitive assessments, rapidly evolving patient conditions, advances in technology, and overwhelming volumes of clinical data (10). Research shows that critical care nurses make an average of 238 decisions per hour (11), while the volume of data generated by a single ICU patient may be up to ten times greater than in other hospital settings, exceeding 1,300 clinical data points per patient per day (11). Even highly trained and experienced nurses may face limitations in memory and information-processing capacity, which can hinder timely and accurate decision-making (3). This substantial cognitive burden may increase the risk of clinical errors, potentially contributing to adverse patient outcomes, including increased morbidity and mortality (12).

In this context, Clinical Decision Support Systems (CDSSs) specifically designed to support the NP, referred to as NP-CDSSs, have the potential to improve nursing decision-making by improving the correctness of NDs, supporting individualized care planning, and enhancing documentation quality (8,13). To guide the development of such systems, Müller-Staub and colleagues (8) developed an internationally accepted standard of best-practice recommendations for NP-CDSSs design and implementation. However, a recent review (14) found that these recommendations have not yet been adequately incorporated into existing systems. The same review (14) also highlighted the need for further studies evaluating implementation outcomes, particularly the impact on ND correctness and the quality of NP application. In addition to these global evidence gaps, local contextual challenges further underscored the need for an adapted solution.

In Lebanon, low digital maturity and overlapping socioeconomic and healthcare crises create additional constraints on healthcare delivery. These challenges were compounded by the reliance of the tertiary medical center involved in this study on a basic electronic medical record (EMR). Together, these factors motivated the development of VIGIL Care, a NP-CDSS tailored to ICU settings with constrained digital infrastructure (15). VIGIL Care integrates SNLs and uses rule-based methods to generate NDs from structured electronic nursing assessment forms and real-time patient data retrieved from the pharmacy, laboratory, admission, and billing modules.

Developing an NP-CDSS is only the first step: its clinical utility ultimately depends on the rigorous evaluation of its impact on nursing practice and patient care. However, the evidence supporting the effectiveness of NP-CDSSs remains limited in two key aspects. First, comprehensive evaluations of NP-CDSS implementation in routine workflows and their contribution to nurses’ clinical reasoning remain scarce (16), particularly in healthcare settings with limited digital maturity (14). Furthermore, recent reviews (14,16) have highlighted a lack of high-quality evidence of the effects of NP-CDSSs on ND performance. In particular, randomized controlled trials (RCTs) and robust before–after studies remain scarce. Much of the available evidence relies on less rigorous study designs, thereby weakening the conclusions that can be drawn about the effectiveness of NP-CDSSs and their impact on clinical practice. This highlights the need for methodologically rigorous evaluations that assess not only the feasibility and implementation of NP-CDSSs but also their ability to improve the quality of nurses’ diagnostic decisions. Second, a central methodological challenge in NP-CDSS evaluation research is the inconsistent use of the term accuracy. In conventional diagnostic research, accuracy refers to the extent to which a diagnosis correctly identifies a patient’s actual clinical condition, assessed by comparing the diagnosis against an independent reference standard or gold standard (17). Applied to NDs, this concept concerns whether a selected diagnosis accuracy reflects the patient’s condition, based on the available evidence. Establishing such correctness requires more than assessing whether a diagnosis is documented clearly, consistently, or in accordance with standardized terminology, it requires evaluating whether the diagnostic judgment itself is clinically justified. However, studies evaluating NDs have often relied on multidimensional scales that assess diagnostic statements in terms of their quality, completeness, relevance, and consistency with documented clinical cues (18). Although these instruments provide valuable insights for the quality of nursing documentation and the coherence of the diagnostic formulation, they do not necessarily establish whether the selected NDs correctly reflect the patient’s condition. Consequently, documentation quality has often served as a proxy for diagnostic accuracy, leaving the clinical correctness of the diagnostic insufficiently assessed (18).

While previous NP-CDSS studies (18) consistently report significant gains in documentation when comparing paper-based records to NP-CDSS–assisted records, the absence of rigorous research designs limits comparability and leaves open the critical question of whether NP-CDSSs truly enhance diagnostic correctness. This was further highlighted by De Graph-Waar (18) who underscored the limited evidence on nurse agreement with gold standards and recommended large-scale studies explicitly testing diagnostic correctness. This gap matters because if nursing interventions are based on inaccurate NDs, opportunities to improve patient outcomes are missed, and care costs may rise (19).

The primary objective of this study was to address these two evidence gaps by rigorously evaluating VIGIL Care, a rule-based NP-CDSS designed to support ICU nurses in formulating NDs, through a RCT study design. First, we assessed diagnostic correctness by comparing NDs generated by VIGIL Care with a gold standard established by an expert nursing panel, thereby evaluating the system’s contribution to improving clinical reasoning and decision making beyond improvements in documentation quality. Second, we measured nurses’ diagnostic decision-making behaviors**,** while also examining their reliance on system recommendations. By jointly assessing ND correctness, performance outcomes, and user-system interaction patterns, this study aims to address a key gap in evidence on NP-CDSSs, providing a comprehensive approach for the assessment of NP-CDSS impact and advancing the evidence base for NP-CDSS use in nursing practice.

## 2- Material and Methods

### *2.1- Study Setting and Electronic Medical Record Infrastructure*

The study was conducted in a tertiary medical center in Beirut, Lebanon, where the electronic medical record (EMR) infrastructure is limited. The system is broadly comparable to an Electronic Medical Record Adoption Model (EMRAM) Stage 2 environment, reflecting a level of digital maturity still encountered in healthcare institutions across many low- and middle-income countries (LMICs) (20).

The hospital information system (HIS) includes electronic modules for Admission, Discharge, and Transfer (ADT), pharmacy management, laboratory services, medical imaging, medical stock management, and operating room scheduling. However, essential clinical documentation functions, including medical orders, medication administration records, clinical flowsheets, and clinical assessment forms, are still paper-based for both physicians and nurses. This hybrid environment, in which administrative and diagnostic information is available electronically while much of clinical documentation remains on paper, provided the context for the implementation and evaluation of VIGIL Care.

### *2.2- VIGIL Care: System Architecture and Diagnostic Reasoning*

Guided by established recommendations for NP-CDSS design (8), we developed VIGIL Care, a standalone, web-based NP-CDSS tailored to ICU settings with constrained digital infrastructure (15). Through an application programming interface (API), VIGIL Care retrieves patient data in real-time from the HIS, including ADT, laboratory, pharmacy, and billing modules. Nurses complete an electronic assessment form based on Gordon’s 11

Functional Health Patterns, covering patient demographics, medical history, functional health information, vital signs, and comprehensive physical examination findings.

Once the form is submitted, the system’s rule-based engine combines nurse-entered assessment data with HIS data to generate NDs using NANDA-I as SNL. Expert-defined rules consider the relationships between NANDA-I diagnostic indicators and their clinical relevance, classified as “High”, “Moderate”, or “Low’, based on Hao et al. and Lunney (9,17). In VIGIL Care, this weighting gives greater importance to the most clinically informative indicators: a single high-importance indicator (H) can trigger a diagnosis, whereas at least three medium-importance indicators (M) are necessary. This approach is a distinctive feature of the system, designed to improve ND precision and reliability (15).

Each suggested ND is accompanied by an explanation of the indicators and values supporting its generation, enabling nurses to confirm or reject the system recommendation or add diagnoses from the NANDA-I 2024–2026 classification. This preserves the nurse’s critical thinking and accountability. Confirmed NDs are then ranked by a criticality level (critical, important, or normal) established by the expert panel to support intervention prioritization. Nurses may adjust the level of selected NDs according to their clinical judgment, and a free-text option allows further flexibility. The version of VIGIL Care evaluated in this trial is identical to that described in (15), with no modification made during the trial.

## 2.3- Study Design and Participants

This single-center, retrospective randomized controlled trial was conducted in June 2025 at the Lebanese Hospital Geitaoui-University Medical Center in Beirut, Lebanon. The study used pseudonymized real-world clinical cases, with no direct patient encounters. The study protocol received approval from the hospital’s Institutional Review Board.

We recruited 32 registered nurses from the hospital’s three critical care departments using a total population sampling approach, without a formal sample size calculation. Recruitment followed an announcement distributed through departmental mailing lists. All nurses with more than three months of ICU experience were eligible; all eligible nurses participated except two who were on maternity or sick leave. Written informed consent was obtained before participation.

Nurses were randomly allocated by the study investigator, using a computer-generated random sequence to eight groups organized into two sets: Groups 1–4 (Set 1) and Groups 5–8 (Set 2). Allocation followed the predefined sequence, with no additional allocation concealment mechanism. No participants were lost or excluded after randomization, and all 32 nurses were included in the analysis. All participants completed a standardized one-hour training session covering the study objectives and procedures, the use of VIGIL Care, the NANDA-I taxonomy for NDs, and the electronic nursing assessment form to be used for documentation.

The randomized controlled trial was conducted and reported in accordance with the CONSORT-AI (Consolidated Standards of Reporting Trials–Artificial Intelligence) guidelines (21).

## ***2.4- Clinical Cases and Gold Standard***

In this randomized crossover study, nurses formulated NDs for pseudonymized ICU patient cases both independently and with VIGIL Care. Diagnostic correctness was assessed by blinded evaluators by comparing nurses’ NDs against a case-specific gold standard established by an independent expert panel.

An initial panel P1 of four expert critical care nurses, each with postgraduate qualifications and more than 10 years of clinical experience and not otherwise involved in the study, selected 12 real patient cases from the hospital’s three critical care departments. The 12 cases were selected to cover a broad range of medical and surgical conditions commonly encountered in critical care, particularly circulatory, neurological, respiratory, and infectious diseases. All patients should have been hospitalized between December 2024 and April 2025.

For each case, a pseudonymized record was created containing all relevant clinical data and documentation covering the period from ICU admission through the morning shift following the first 48 hours of hospitalization. The records reproduced the clinical information available through the HIS and paper-based documentation, including laboratory results, radiology reports, prescriptions, medication administration records, nursing and medical notes, care plans, consultation notes, and clinical assessments. The P1 panel also prepared a structured summary of each patient’s presenting illness, relevant medical and surgical history, and clinical course, and they completed the electronic nursing assessment form previously described (15). Each case included a complete assessment form and HIS data extract.

The 12 cases were randomly allocated to two clusters (Cluster 1: Cases 1–6; Cluster 2: Cases 7–12). APACHE II scores ranged from 6 to 26, corresponding to predicted mortality rates from 8% (low risk) to 55% (very high risk). Mean predicted mortality was 27% in Cluster 1 and 22% in Cluster 2.

A second independent expert panel P2 comprising seven critical care nurses, each with postgraduate qualifications and more than 10 years of ICU experience, and one internal medicine physician established the gold standard. After reviewing the records prepared by P1, panel P2 developed a consensus list of correct NDs for each case. Disagreements were resolved through discussion until consensus was reached.

## ***2.5- Study Protocol***

We used a sequential group crossover design (22). Nurses in Set 1 assessed cases from Cluster 1, whereas nurses in Set 2 assessed cases from Cluster 2. Each nurse reviewed six cases, three without VIGIL Care and three with the system. Case order and intervention sequence were balanced across groups to minimize learning effects (see Figure 1). Participants were physically separated during the evaluations. In the control condition (without VIGIL Care), nurses independently reviewed pseudonymized case records and electronic nursing assessment forms to identify applicable NDs. In the intervention condition (with VIGIL Care), they reviewed the same materials alongside the system’s diagnostic suggestions which were generated by combining assessment data with information automatically retrieved from the HIS. Nurses could accept or reject NDs proposed by VIGIL Care, and add NDs of their own. VIGIL Care operated on a dedicated trial workstation and retrieved HIS data through an automated read-only interface, without requiring vendor-specific hardware. Blinding of participants and intervention providers was not feasible given the nature of the intervention. However, outcome assessors remained blinded to treatment allocation throughout the study.

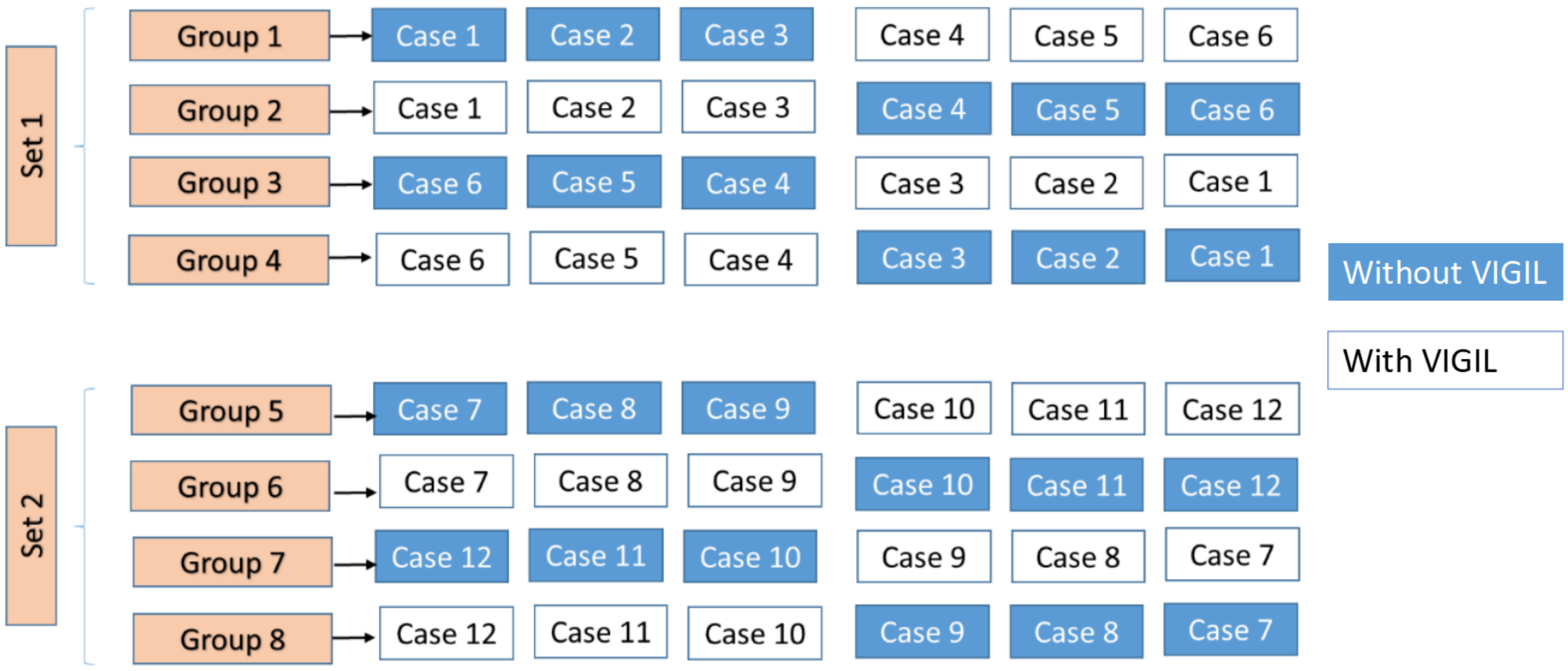

Figure 1: Randomized Crossover Protocol for VIGIL Care evaluation

## ***2.6- Data Collection and Outcomes***

Demographic and professional characteristics were collected for each nurse, including age, gender, years of nursing experience, and highest academic degree. For every clinical case, the NANDA-I (2024-2026)-encoded NDs selected by the participant were recorded, along with the time elapsed from the start of case review to completion of ND decisions.

The primary outcome of the study was the diagnosis correctness, defined as the proportion of correctly classified NDs among the 18 candidate diagnoses considered for each case, using the expert-established gold standard (panel P2). Secondary outcomes included (i) the recommendation acceptance rate defined as the proportion of VIGIL Care-recommended NDs accepted by nurses, (ii) the system diagnostic performance (sensitivity and specificity of VIGIL Care for each of the 18 NDs), (iii) the decision time to complete diagnostic decisions with and without VIGIL Care, (iv) the factors associated with performance such as the associations of nurse characteristics (e.g., gender, academic qualification, and clinical experience) and case characteristics (e.g., case identity, presentation order, and severity) with diagnostic correctness and decision time, and (v) nurse–system interaction and reliance, e.g., patterns of agreement and disagreement between nurses’ diagnostic decisions and VIGIL Care recommendations, including nurses’ responses to correct and incorrect system recommendations.

## *2.7- Statistical Analysis*

All analyses were performed using R version 4.5.1. Statistical tests were two-sided, with a significance level of 5%, unless otherwise specified. The unit of observation was the nurse–case assessment. As each of the 32 nurses assessed six cases with 18 diagnosis (present or absent) per cases, the dataset comprised 3,456 assessments.

A diagnosis present in both the nurse’s list and the gold standard was classified as correct and true positive; a diagnosis absent from both was classified as correct and true negative. Diagnoses identified by the nurse but absent from the gold standard were classified as incorrect and false positives, whereas diagnoses present in the gold-standard but not identified by the nurse were classified as incorrect and false negatives.

Response times were measured on a per-case basis (not per diagnosis), and log-transformed before analysis to reduce the influence of extreme values. The mean, per-nurse, diagnostic correctness and decision time were compared between the two conditions with or without VIGIL Care, using paired t-tests.

To investigate diagnosis-specific and case-specific differences in diagnostic correctness, separate Welch two-sample t-tests (23) were conducted for each of the 18 NDs and each of the 12 cases. Šidák correction (24) was applied to account for multiple testing, yielding significance thresholds of 0.285% for the 18 diagnosis-specific comparisons and 0.4% for the 12 case-specific comparisons.

Global linear mixed-effects models (GLMMs) and linear mixed-effects models (LMMs) (25) were used to examine associations between nurse and case characteristics with diagnostic correctness, and decision time, respectively. GLMMs were selected to accommodate random effects and distinguish them from fixed effects. Type III analysis of variance (ANOVA) (26) was used to calculate p-values. Each model included two random effects, case ID and nurse ID, capturing the random variation related to the patient and the nurse abilities (with a random slope for nurse ID, capturing the per-nurse variation of the CDSS impact), and various fixed effect variables, including condition (with or without VIGIL Care) and others depending on the model. The following models were considered, each having additional fixed variables:

1. Protocol characteristics impact on diagnostic correctness: the following protocol-dependent fixed effects were tested simultaneously: cross-over period, group intervention order (i.e. with or without CDSS first), group case order (i.e. ascending 1-2-3… or descending 6-5-4…), and case order within period (1, 2 or 3).
2. Nurse gender impact on diagnostic correctness, and interaction with condition.
3. Nurse highest academic degree impact on diagnostic correctness, and interaction with condition.
4. Nurse years of nursing experience impact on diagnostic correctness, and interaction with condition.
5. Case severity (evaluated by APACHE II score) impact on diagnostic correctness, and interaction with condition.
6. VIGIL Care correctness impact on diagnostic correctness and its interaction with condition, to analyze whether the correctness of system recommendations was associated with nurses’ diagnostic correctness.
7. Nurse highest academic degree impact on diagnostic correctness, when VIGIL Care recommendations were incorrect.
8. Protocol characteristics impact on decision time: similar to model #1 but for decision time.
9. Case order impact on decision time, and its interaction with condition, for testing learning effect.

The primary analyses focus on the effects of the study condition on decision correctness (Model #1) and decision time (Model #8), as well as the effect of VIGIL Care recommendation correctness (Model #6). All other analyses are exploratory and aim to assess the influence of various nurse- and case-level characteristics, as well as their interactions with the use of VIGIL Care.

# 3- Results

## *3.1- Characteristics of Recruited Nurses*

Among the 32 critical care nurses participating in the study, 19 (59.4%) were female and 13 (40.6%) were male. The mean age was 27.3 years (SD = 7.2), and mean clinical experience was 6.4 years (SD = 7.0). Most participants held a bachelor’s degree (78.1%), six (18.8%) held a master’s degree, and one (3.1%) held a technical nursing diploma (see Table 1).

*Table 1: Characteristics of the recruited nurses*

| **Nurses’ Demographic Characteristics** | | **Set 1** | **Set 2** | **Total** |
| --- | --- | --- | --- | --- |
| **Gender** | Female [N,(%)] | 10 (31,25) | 9 (28,12) | 19 (59.38) |
| | Male [N,(%)] | 6 (18,75) | 7 (21,88) | 13 (40.62) |
| **Highest Academic Degree** | Bachelor in nursing [N,(%)] | 12 (37,5) | 13 (40,63) | 25 (78.12) |
| | Technical Diploma in nursing [N,(%)] | 1 (3,13) | - | 1 (3.13) |
| | Master’s degree in nursing [N,(%)] | 3 (9,37) | 3 (9,37) | 6 (18.75) |
| **Age** [years (SD)] | | 28.37 (6.89) | 27.25 (7.71) | 27.28 (7.22) |
| **Years of clinical experience** [years) (SD)] | | 6.43 (6.53) | 6.40 (7.60) | 6.42 (6.97) |

## ***3.2- Diagnostic Correctness and Classification Performance With and Without VIGIL Care***

A total of 2,655 NDs were generated across all clinical cases. Of these, 2,234 (84.1%) corresponded to the 18 NDs covered by VIGIL Care’s predefined rules, with an average of 11.64 NDs per case (SD = 2.65). Nurses also proposed 421 additional NDs (15.9% of the total) from the NANDA-I 2024–2026 classification that were outside the system’s rule set, averaging 2.19 additional NDs per case (SD = 1.98).

When using VIGIL Care, nurses correctly identified a mean of 14.5 correct NDs out of the 18 candidate NDs (95% CI: 14.1–14.9), corresponding to 80.6% mean diagnostic correctness. Without VIGIL Care, nurses correctly identified a mean of 13.1 correct NDs (95% CI: 12.7–13.6), corresponding to 73,0% mean diagnostic correctness. This difference was highly significant ($p = 8.8 \times 10^{-5}$, paired t-test).

Across individual diagnoses, diagnostic correctness with VIGIL Care was generally comparable to or higher than that achieved by the nurses without decision support. Significant improvements after Šidák adjustment ($p < 0.0028$) were observed for *Risk for Acute Confusion, Risk for Shock, and Excessive Anxiety*. By contrast, correctness for *Inadequate Fluid Volume* was lower with VIGIL Care than without it (35% vs. 52%), although the difference was not statistically significant after adjustment ($p = 0.0198$; see Table 2).

On the other hand, and as shown in Table 2, VIGIL Care alone demonstrated high overall sensitivity and specificity (91% and 77%, respectively) and across most NDs, generally outperforming nurses both with and without the system. Exceptions included *Excessive Fluid Volume* and *Inadequate Fluid Volume*, which showed low sensitivity and/or specificity for both VIGIL Care alone and nurses using the system. For *Ineffective Breathing Pattern*, VIGIL Care achieved the highest specificity, whereas nurses without VIGIL Care demonstrated higher sensitivity. Several diagnoses, *i.e*., *Excessive Anxiety, Inadequate Nutritional Intake, Risk of Acute Confusion, Risk of Infection, Risk of Shock, Risk for Aspiration,* and *Risk for impaired Oral Mucous Integrity*, were best identified by VIGIL Care alone. By contrast, *Risk for Shock* consistently showed low specificity across all groups.

Overall, VIGIL Care alone provided the strongest and most consistent diagnostic performance, although fluid imbalance diagnosis remained challenging. When nurses’ performance was compared directly between conditions (with and without VIGIL Care), sensitivity increased from 86% without VIGIL Care to 88% with the system, while the specificity increased from 52% to 64%. Table 2 summarizes diagnostic correctness, sensitivity, and specificity for each ND for VIGIL Care alone, nurses using VIGIL Care, and nurses without decision support.

### *3.3- Effect of VIGIL Care on Decision Time*

Nurses took significantly longer to make diagnostic decisions when using VIGIL Care, with a mean decision time of 7 min 25 s per case (95% CI: 6.8–8.0 min), compared with 5 min 45 s without the system (95% CI: 5.3–6.2 min). This represents an average increase of 1 min 40 s ($p = 0.0077$, paired t-test on log-time, see Supplementary material 1). This increase was most pronounced during the first cases evaluated and progressively diminished from the fourth case onward, suggesting a learning effect ($p < 0.079$). When the analysis was restricted to the last three cases assessed by each nurse, the difference in decision time was no longer statistically significant ($p = 0.065$).

*Table 2: Diagnostic correctness and classification performance with and without VIGIL Care*

| Diagnostic | VIGIL Care ALONE | | NURSE WITHOUT VIGIL Care | | NURSE WITH VIGIL Care | | Differential | | Correctness | | | p value: Diff nurses Correctness with/without VIGIL Care Significance threshold |
|---|---|---|---|---|---|---|---|---|---|---|---|---|
| | Sens. | Spec. | Sens. | Spec. | Sens. | Spec. | Sens. Nurses with VIGIL - Nurses without VIGIL | Spec. Nurses with VIGIL - Nurses without VIGIL | VIGIL Care | Nurses Without VIGIL Care | Nurses With VIGIL Care | |
| Excessive anxiety | 100% | 100% | 87% | 67% | 98% | 91% | 11% | 24% | 100% | 76% | 95% | 0.0002* |
| Excessive fluid volume | 20% | 86% | 25% | 90% | 26% | 90% | 1% | 0% | 58% | 60% | 65% | 0.5534 |
| Inadequate fluid volume | 40% | 29% | 63% | 45% | 43% | 30% | -20% | -15% | 33% | 52% | 35% | 0.0198 |
| Inadequate nutritional intake | 100% | 83% | 69% | 75% | 76% | 80% | 7% | 5% | 92% | 71% | 77% | 0.3264 |
| Ineffective airway clearance | 80% | 71% | 79% | 66% | 78% | 68% | -1% | 2% | 75% | 71% | 72% | 0.8740 |
| Ineffective breathing pattern | 82% | 100% | 95% | 49% | 85% | 57% | -10% | 8% | 83% | 74% | 78% | 0.5014 |
| Risk for acute confusion | 100% | 100% | 83% | 49% | 89% | 83% | 6% | 34% | 100% | 66% | 88% | 0.0003* |
| Risk for adult falls | 100% | - | 100% | 0% | 100% | 0% | 0% | 0% | 100% | 74 | 84 | 0.0763 |
| | | | | | | | | | | % | % | |
| Risk for adult pressure injury | 92% | - | 93% | 20% | 93% | 22% | 0% | 2% | 92% | 85% | 86% | 0.8366 |
| Risk for aspiration | 100% | 86% | 73% | 74% | 88% | 78% | 15% | 4% | 92% | 74% | 82% | 0.1642 |
| Risk for corneal injury | 100% | 100% | 95% | 84% | 97% | 94% | 2% | 10% | 100% | 86% | 95% | 0.0482 |
| Risk for imbalanced blood pressure | 100% | - | 100% | 0% | 100% | 0% | 0% | 0% | 100% | 78% | 91% | 0.0170 |
| Risk for impaired intestinal elimination | 80% | 50% | 81% | 63% | 81% | 53% | 0% | -10% | 75% | 78% | 76% | 0.7329 |
| Risk for impaired oral mucous integrity | 88% | 75% | 81% | 54% | 85% | 66% | 4% | 12% | 83% | 70% | 78% | 0.1902 |
| Risk for impaired water electrolyte balance | 100% | 0% | 100% | 0% | 100% | 0% | 0% | 0% | 92% | 76% | 92% | 0.0031 |
| Risk for infection | 100% | 100% | 92% | 17% | 100% | 44% | 8% | 27% | 100% | 88% | 90% | 0.6525 |
| Risk for shock | 100% | 50% | 91% | 8% | 96% | 24% | 5% | 16% | 92% | 56% | 80% | 0.0003* |
| Risk for thrombosis | 100% | - | 100% | 0% | 100% | 0% | 0% | 0% | 100% | 78% | 88% | 0.0860 |
| Grand Total | 91% | 77% | 86% | 52% | 88% | 64% | 2% | 12% | 87% | 73% | 81% | - |

Sens. = Sensitivity Spec. = Specificity *=statistically significant

### ***3.4- Effect of Nurse and Patient Characteristics on Diagnostic Correctness***

Highest degree obtained has a significant impact on diagnostic correctness ($p = 0.011$), with nurses having a master’s degree achieving higher diagnostic correctness than those with lower qualifications (80,9% vs. 75,3%), regardless of VIGIL Care use. No significant interactions were found between VIGIL Care use and educational level, years of clinical experience, or gender, suggesting that the effect of VIGIL Care did not differ significantly across these nurse characteristics (see Table 3).

At the patient level, diagnostic correctness with VIGIL Care was generally comparable to or higher than that achieved without the system across nearly all cases. Case order had no significant effect on diagnostic correctness ($p = 0.22$). APACHE II severity scores were not significantly associated with diagnostic correctness ($p = 0.051$), nor was their interaction with VIGIL Care use significant ($p = 0.22$). This suggests that VIGIL Care effectiveness remains consistent across both less complex and highly severe cases.

*Table 3: Influence of nurse characteristics on diagnostic correctness and their Interaction with VIGIL Care ($p<0.01$)*

| | | **Diagnostic Correctness** | | |
|---|---|---|---|---|
| **Factors** | | **Percentage** | **p-value** | **p-value of the interaction with the use of VIGIL Care** |
| **Highest Academic Degree** | **BS** | 75.3 % | 0.011 * | 0.96 |
| | **LT** | 89.8 % | | |
| | **Master’s degree** | 80.7 % | | |
| **Gender** | **Female** | 77.7 % | 0.36 | 0.63 |
| | **Male** | 75.5 % | | |
| **Years of clinical experience** | | | 0.65 | 0.65 |
| **Use of VIGIL Care** | | | $1.3 \times 10^{-6}$ * | - |

*=statistically significant

## *3.5- Nurse–System Interaction, Reliance on Recommendations, and Error Analysis*

A highly significant interaction was observed between VIGIL Care use and the correctness of its recommendations ($p < 2.2 \times 10^{-16}$*). When the system’s recommendations matched the gold standard, nurses’ diagnostic correctness increased to 88.5%, as compared with 76.5% without decision support. This finding underscores the system’s capacity to enhance decision-making when its guidance is accurate. However, in 11.5% of cases where VIGIL Care provided correct recommendations, nurses chose to not follow its advice, suggesting occasional misplaced confidence in personal judgment.

Conversely, when VIGIL Care recommendations were incorrect, nurses made more diagnostic errors when using the system than when working independently (72.3% vs. 50.9%). The overall recommendation acceptance rate was 86.4%, indicating that nurses frequently incorporated system recommendations into their decisions, irrespective of their accuracy. This finding underscores the system’s strong influence on clinical judgment, positively but also negatively.

The Weight of Advice (WoA), calculated using the approach described by Harvey and Fischer (27), was 0.54, which indicates that, on average, nurses shifted their diagnostic decisions 54% toward VIGIL Care recommendations. Table 4 presents additional user–system interaction metrics, adapted from (28): correct reliance on the system (88.5%), over-reliance on incorrect system recommendations (72.32%), appropriate rejection of incorrect recommendations (27.68%), and rejection of correct recommendations (11.5%).

Overall, these findings indicate that VIGIL Care does improve diagnostic correctness when its recommendations are accurate but may also increase errors when its recommendations are incorrect. The high acceptance rate and WoA value further highlight the system’s influence on nurses’ diagnostic decisions, underscoring the importance of maintaining critical clinical judgment when using decision support.

*Table 4: Nurse-system decision interactions and reliance matrix*

| | **VIGIL CARE proposals** | **Nurse decision** | **Number of decisions** | % of decisions |
|---|---|---|---|---|
| **With VIGIL CARE** | VIGIL CARE ≠ GS | Nurse ≠ GS | 162 | 72.32% |
| | | Nurse = GS | 62 | 27.68% |
| | VIGIL CARE = GS | Nurse ≠ GS | 173 | 11.50% |
| | | Nurse = GS | 1331 | 88.50% |
| **Without VIGIL CARE** | VIGIL CARE ≠ GS | Nurse ≠ GS | 114 | 50.89% |
| | | Nurse = GS | 110 | 49.11% |
| | VIGIL CARE = GS | Nurse ≠ GS | 353 | 23.47% |
| | | Nurse = GS | 1151 | 76.53% |

| | **Nurse = VIGIL Care Output** | **Nurse ≠ VIGIL Care Output** |
|---|---|---|
| **VIGIL Care = GS** | **Correct system reliance rate**<br>**88.5%** | **Incorrect Self-reliance rate (or under-reliance rate)**<br>**11.5%** |
| **VIGIL Care ≠ GS** | **Over-reliance rate with system**<br>**72.3%** | **Correct Self-reliance rate**<br>**27.68%** |
| **Advice acceptance rate** | $\frac{(Nurse = GS \vee VIGIL\ Care = GS) + (Nurse \neq GS \vee VIGIL\ Care \neq GS)}{VIGIL\ Care = GS + VIGIL\ Care \neq GS} = 86$ | |
| **Weight-on-Advice** | $\frac{Correctness\ without\ VIGIL\ Care\ -\ Correctness\ with\ VIGIL\ Care}{Correctness\ without\ VIGIL\ Care\ -\ Correctness\ of\ VIGIL\ Care\ only}$ = **0.54** | |

GS = Gold Standard

# 4- Discussion

## *4.1- Methodological Strengths of the VIGIL Care Evaluation*

Recent reviews have highlighted the scarcity of randomized controlled trials and before–after studies examining the impact of NP-CDSSs on diagnostic accuracy (14,16,29). The present evaluation addresses this gap through several methodological strengths. First, the randomized crossover design allowed each nurse to serve as their own control, strengthening the comparison between diagnostic performance with and without VIGIL Care. Second, although the study included a relatively small number of nurses (n = 32) and clinical cases (n = 12), the repeated assessments generated 2,655 NDs, providing a substantial number of diagnostic observations. This exceeds the numbers of diagnostic decisions analyzed in comparable studies by Ciqueto Peres et al., Ho et al., and Dos Santos Diogo et al., which examined 245, 404, and 325 decisions, respectively (30–32). However, these repeated observations should not be interpreted as independent, given their clustering within nurses and cases. Third, evaluating performance at the level of each individual ND made it possible to identify diagnoses for which VIGIL Care provided the greatest benefit and those that remained challenging. Finally, assessing nurse-system interactions through recommendation acceptance, appropriate reliance, and rejection of incorrect advice provided insights into how system accuracy influenced clinical decisions.

This approach extends beyond overall diagnostic performance to examine potential risks associated with automation bias, an important consideration for the safe implementation of NP-CDSSs.

### ***4.2- Impact of VIGIL Care on Nursing Diagnostic Decision Making***

Previous studies consistently reported improvements in nursing documentation quality following the introduction of NP-CDSSs, often measured using tools such as Q-DIO (13,32–34). Although documentation quality and diagnostic correctness are distinct outcomes, this evidence supports the potential value of computerized decision support in nursing practice. Ho et al. (31), whose study is methodologically closest to ours, reported an increase in diagnostic accuracy from 75% without decision support to 94% with the system.

Despite differences in study design and outcome definitions that preclude direct comparison, our findings are consistent with the broader evidence suggesting that NP-CDSSs can improve ND decision-making. Diagnostic correctness increased significantly from 73.0% without the system to 80.6% with the system. Significant improvements were especially observed for *Risk for Acute Confusion*, *Risk for Shock*, and *Excessive Anxiety*.

The improvement was generally observed across clinical cases, with no significant interaction between system use and case identity, severity, or presentation order. These findings suggest that VIGIL Care can support diagnostic decision-making across a range of ICU cases, although its effectiveness may vary by diagnosis and should not be assumed to be uniform in every clinical context.

### ***4.3- Diagnostic Performance Across Nursing Diagnoses***

Accurate NDs are essential for identifying actual and potential patient problems and informing appropriate nursing interventions (35). In contrast, inaccurate diagnoses may lead to missed care opportunities, inappropriate interventions, or prolonged treatment, potentially compromising patient outcomes (36).

VIGIL Care alone achieved an overall sensitivity of 91% and specificity of 77%, generally outperforming nurses working with or without the system. When nurses used VIGIL Care, sensitivity increased from 86% to 88%, while specificity increased from 52% to 64%. These findings indicate that the system was associated with a more substantial improvement in specificity than in sensitivity. However, performance varied considerably across diagnoses.

Four patterns emerged from the diagnosis-specific analyses:

1. **Diagnoses for which VIGIL Care improved sensitivity and/or specificity.** These included *Risk for aspiration*, *Excessive anxiety*, *Risk for acute confusion*, *Risk for corneal injury*, *Risk for impaired oral mucous integrity,* *Risk for infection*, and *Risk for shock*. The integration of data from multiple HIS modules, including medication and laboratory information, may help explain these improvements by providing additional indicators to support diagnostic recommendations.

2. **Diagnoses for which performance was already high or did not differ significantly when using VIGIL Care.** These included *Ineffective airway clearance, Risk of falls, Risk for pressure injury, Risk for imbalanced blood pressure, Risk for impaired water-electrolyte balance, and Risk for thrombosis*. These diagnoses may be readily recognized from routine ICU assessments, potentially limiting the additional benefit of decision support. This interpretation, however, requires further investigation.
3. **Diagnoses that remained challenging with and without VIGIL Care.** *Excessive fluid volume and Inadequate fluid volume* showed low sensitivity and/or specificity regardless of the use of Vigil Care. Differentiating fluid-volume disturbances in critically ill patients can be difficult because their clinical status may change rapidly and diagnosis often requires the integration of physical examination findings, laboratory results, imaging, and treatment information. Future versions of VIGIL Care could improve diagnostic differentiation by explicitly presenting both supporting and contradictory indicators. Clinicians may give greater weight to evidence that confirms an initial hypothesis while overlooking conflicting information, a pattern that can undermine diagnostic accuracy (17). Presenting evidence on both sides may encourage more balanced clinical reasoning.
4. **Diagnoses for which VIGIL Care performed less well than nurses working without the system.** *Ineffective breathing pattern* and *Risk for impaired intestinal elimination* are generally straightforward for nurses because their indicators are readily observable. However, CDSS performance depends on accurate, current, and complete documentation. Insufficient or outdated data may impair system reasoning and reduce diagnostic performance.

Despite VIGIL Care’s influence, nurses also added diagnoses that were not suggested by VIGIL Care. This demonstrates that they continued to contribute their own clinical interpretations rather than relying exclusively on system outputs. Such independent reasoning remains essential because system recommendations may be incomplete or incorrect, which highlights the continued importance of human oversight in technology-enabled care.

### *4.4- Impact of VIGIL Care on Decision-Making Time*

Using VIGIL Care increased mean decision time. However, this increase was most pronounced during the initial assessments and diminished from the fourth case onward. Among the last three cases assessed by each nurse, the difference was no longer statistically significant. This pattern suggests a learning effect, whereby familiarity with the system may reduce its initial time burden.

Gender, education level, and years of clinical experience were not significantly associated with decision time, and none showed a significant interaction with system use. These findings suggest that the initial increase in decision time was primarily associated with using the system rather than with the nurse characteristics examined.

Although VIGIL Care improved diagnostic correctness, its initial time cost should be considered when planning implementation. Training and opportunities for repeated use may help nurses become familiar with the interface and integrate it more efficiently into their workflow. This is consistent with evidence that health information technologies may initially slow task completion before users become more proficient (37). Further evaluation in routine clinical practice is needed to determine whether these time patterns persist outside the study setting.

### ***4.5- Nurse Characteristics, Diagnostic Variability, and Standardization of Clinical Reasoning***

Diagnostic errors can compromise care by leading to missed or inappropriate nursing interventions and inefficient resource use (38). According to Benner’s novice-to-expert model (39), expert nurses use intuitive, holistic understanding to recognize patterns and reach rapid, accurate diagnoses, whereas novices rely more on explicit rules and stepwise analysis. This intuition develops through deep clinical and reflective experience, supporting flexible problem recognition and resolution (39).

In this study, no significant interactions were observed between VIGIL Care use and educational level or years of experience. Thus, although nurses with a master's degree performed better overall, the study did not detect significant differences in the effect of VIGIL Care across these professional characteristics. This is consistent with the possibility that the system can support nurses with different educational and experience profiles. Similar findings have been reported with the PROCENF NP-CDSS (36).

At the patient level, diagnostic correctness varied significantly across cases, suggesting differences in diagnostic difficulty. However, APACHE II severity scores were not significantly associated with diagnostic correctness, and no significant interaction was found between severity and VIGIL Care use. These findings suggest that measured illness severity alone does not explain diagnostic performance or its response to decision support.

### ***4.6-Nurses-System interaction: Over-reliance, Automation Bias and Risk of Deskilling***

Understanding how nurses respond to system recommendations is essential because diagnostic support can improve decisions when accurate but may also amplify errors when incorrect. In this study, the Weight of Advice (WoA), calculated using the approach described by Harvey and Fischer (27), was 0.54, indicating that nurses' diagnostic decisions shifted, on average, 54% toward VIGIL Care's recommendations. This exceeds the mean WoA of 0.39 (95% CI: 0.37–0.42) reported in a meta-analysis of decision-making across contexts (40), suggesting that VIGIL Care exerted a substantial influence on nurses' judgments. However, comparisons should be interpreted cautiously because the tasks and measurement methods may differ.

The overall acceptance rate of VIGIL Care recommendations was 86.4% compared with 70% reported for PROCEnf-USPVR in real-world practice (30) and 73.2% for HANDS in a simulation study (41). VIGIL Care's integration of nursing assessments with medical diagnoses, laboratory results, and medication data, together with its presentation of patient-specific information supporting each recommendation, may have contributed to this high acceptance rate. However, because these features were evaluated as part of a single intervention, their individual contributions to recommendation acceptance could not be isolated. Previous research suggests that explanations accompanying decision-support recommendations can influence trust and advice-taking (42).

Nurses’ responses differed according to the accuracy of the system’s recommendations. When VIGIL Care recommendations were correct (matched the gold standard), diagnostic correctness increased to 88.5%, compared with 76.53% without decision support. However, when recommendations were incorrect, the proportion of diagnostic errors increased to 72.32% with the system, compared with 50.89% without it. Nurses appropriately rejected 27.68% of incorrect recommendations but also rejected 11.5% of correct ones. Thus, accurate system recommendations improve performance, whereas incorrect ones may mislead users.

These findings illustrate the tension between automation bias and independent clinical judgment. Automation bias occurs when users place excessive reliance on automated recommendations, even when contradictory evidence is available (43). Conversely, rejecting a correct recommendation may reflect excessive reliance on one's own judgment or insufficient use of available support (44). The observed pattern indicates that nurses did not rely on VIGIL Care uniformly: its influence could improve or undermine diagnostic correctness depending on the accuracy of its output.

Explainability and transparency may support informed decision-making, but they do not guarantee appropriate reliance. Explanations can increase confidence in a recommendation even when it is incorrect, potentially reinforcing automation bias (45). In addition, excessive dependence on automated systems may contribute to deskilling, the deterioration of professional skills through reduced practice or reliance on automation (46). Although NP-CDSSs are intended to support rather than replace nursing judgment, previous qualitative evidence suggests they may narrow clinical perspectives or encourage passive acceptance of system-generated proposals, potentially limiting critical thinking and professional autonomy (47).

These risks reinforce the importance of designing and implementing NP-CDSSs in ways that promote active engagement, preserve independent clinical reasoning, and encourage users to verify recommendations rather than accept them automatically.

### ***4.7- Strategies to Promote Appropriate Reliance and Critical Thinking***

Maximizing the benefits of NP-CDSSs requires a balance between decision support and the preservation of independent clinical judgment. Critical thinking enables nurses to consider patient-specific needs, evaluate uncertainty, examine alternative explanations, and make evidence-informed decisions (48). Although transparency can help users understand system recommendations, explanations should also communicate uncertainty and the possibility of error rather than simply making the system's reasoning visible (49).

Several principles could guide future development and implementation of VIGIL Care. First, explanations should balance clarity with sufficient clinical detail. Oversimplified explanations may hide uncertainty and encourage unwarranted confidence, whereas overly complex explanations may increase cognitive load. Patient-specific rationales should therefore be presented in a clear, concise format, with uncertainty or confidence information where methodologically justified (50).

Second, systems should promote active verification and cognitive engagement rather than passive acceptance. Cognitive forcing functions can prompt clinicians to form an initial judgment before viewing a system recommendation, potentially reducing automation bias and supporting analytical reasoning (51). However, these approaches may increase cognitive effort and disrupt workflow. Simpler mechanisms, such as requiring users to review and explicitly accept or reject recommendations, may be easier to integrate into practice but may not be sufficient under conditions of high workload or stress. User interaction and error-reporting mechanisms should therefore balance clinical engagement, usability, and workflow requirements (52).

Third, structured training and continuous evaluation are essential. Training should address both the strengths and limitations of NP-CDSSs, including the possibility of incorrect recommendations, while reinforcing the importance of independent clinical judgment (53). Monitoring interaction metrics, such as recommendation acceptance, diagnostic correctness, and WoA, over time may help identify patterns of overreliance or under-reliance and support trust calibration.

Finally, these safeguards should be incorporated throughout the system lifecycle, from rule development and interface design to implementation and post-deployment evaluation. For VIGIL Care, particular priorities include refining rules for challenging diagnoses, improving the presentation of contradictory clinical indicators, and maintaining the transparency of recommendations without encouraging uncritical trust. Together, these strategies may help foster appropriately calibrated reliance on VIGIL Care, strengthen nurse–system collaboration, and reduce the risks of automation bias while preserving the central role of clinical judgment in nursing diagnosis.

### ***4.8- Limitations***

Several limitations should be considered when interpreting these findings. First, although the study included more NDs and patient cases than several comparable studies and focused on commonly used critical care diagnoses, VIGIL Care was evaluated against a predefined set of NDs. Its performance across a broader range of diagnoses remains to be established. Moreover, the simulated, pseudonymized setting may not fully reflect the complexity, interruptions, and time pressure of routine clinical practice. Although the study design accounted for learning and sequence effects, assessing multiple cases consecutively may still have influenced nurses’ decision-making. The absence of a maximum decision time may also have affected the results, as nurses in clinical practice often need to make decisions under tighter time constraints. As a single-center study involving nurses from one institution, the findings may not be generalizable to other clinical settings; multicenter studies and external validation are therefore warranted.

Second, VIGIL Care was only partially integrated with the HIS. Although it accessed laboratory, medication, and administrative data, it did not retrieve information from key sources such as radiology reports, medical assessments, consultation notes, and broader clinical documentation. The resulting gaps in available information may have affected diagnostic performance. In addition, the system relied on expert-defined rules that classified the clinical relevance of NANDA-I diagnostic indicators into three levels: high, moderate, and low. Although this approach supports consistent and practical rule-based inference, it may not fully capture the complexity of clinical reasoning and may be subject to expert judgment. The balance between simplicity and diagnostic comprehensiveness therefore warrants further evaluation. Improvements to the system’s interface and usability are also needed before broader implementation.

Third, the reference standard was established by experts through detailed reviews of patient records, meaning that the designated diagnoses depended on the information documented in those records. Incomplete or insufficiently detailed documentation may therefore have affected the gold standard and, consequently, the estimated diagnostic correctness of nurses and VIGIL Care. This limitation highlights the potential influence of documentation quality on the evaluation of diagnostic decision-support systems.

Overall, these findings should be interpreted taking into account the study’s simulated, single-center design, the system’s incomplete access to clinical information, and the documentation-dependent nature of the reference standard. Further evaluation in diverse clinical settings, using broader diagnostic coverage and more comprehensive data integration, is needed to establish the system’s performance and applicability in routine practice.

### ***4.9- Future perspectives***

Future development of VIGIL Care will focus on extending support to all stages of the nursing process, linking NDs to patient outcomes, and incorporating validated risk assessment tools, such as those for pressure ulcer and falls. Planned enhancements also include broader integration with relevant EMR modules, alerts for missing or conflicting data, and improvements of the user interface. Two additional priorities are to strengthen diagnosis prioritization and develop mechanisms for identifying and resolving conflicting diagnostic indicators, thereby supporting nurses in evaluating complex or uncertain cases. These features, not explicitly cited in the internationally consented standard for NP-CDSS (8), could further strengthen clinical reasoning and should be considered alongside relevant NP-CDSS design standards.

Machine learning (ML) and natural language processing (NLP) could complement rule-based approaches by improving the identification of relationships between patient cues and nursing diagnoses, automating risk assessments, and reducing documentation burden (54). Although ML models have demonstrated promising performance in certain nursing risk assessment tasks, their explainability, reliability, and integration into clinical workflows remain important challenges. Generative AI and large language models (LLMs) may enable more dynamic support throughout the nursing process (55). By processing information from multiple sources and helping structure clinical narratives using standardized nursing terminologies, these technologies could facilitate documentation and improve workflow integration. However, their use in clinical settings will require rigorous evaluation of diagnostic reliability, reasoning robustness, and safety, as well as appropriate data governance, interoperable health information infrastructures, and regulatory oversight (56). Future development should therefore prioritize clinically validated, transparent, and human-centered solutions that complement rather than replace nurses’ professional judgment.

# 5- Conclusion

This randomized controlled crossover study evaluated the NP-CSS VIGIL Care by comparing nurses’ diagnostic performance with and without the system support and examining nurse–system interactions. To our knowledge, this is the first randomized evaluation to combine these two perspectives. VIGIL Care significantly improved diagnostic correctness, from 73.0% without decision support to 80.6% with the system. However, its use increased mean decision time by 1 min 40 s per case, with this increase diminishing as nurses gained experience using the system.

The findings also highlight an important limitation of decision support: although nurses’ diagnostic correctness improved when VIGIL Care’s recommendations were correct, incorrect recommendations were associated with more diagnostic errors. These results underscore the importance of refining diagnostic rules, improving data quality, and designing interfaces and training strategies that encourage critical appraisal and appropriate reliance on system recommendations.

Future research should assess VIGIL Care in real-world clinical settings and across multiple institutions, with broader diagnostic coverage and more comprehensive integration of EMRs. Longitudinal studies are also needed to examine sustained effects on diagnostic performance, decision-making practices, workflow, and, ultimately, patient outcomes. Although VIGIL Care’s current integration with the HIS provides a foundation for implementation, greater interoperability, improved usability, and continued external validation remain important priorities, particularly in healthcare settings in low- and middle-income healthcare environments.

Overall, VIGIL Care demonstrates potential as a tool to support nursing diagnostic decision-making in critical care. Realizing this potential will depend on maintaining a balance between reliable system recommendations, efficient clinical workflows, and nurses’ continued engagement in independent clinical reasoning.

## CRediT authorship contribution statement

**Cynthia Abi Khalil:** Writing – original draft, Project administration, Methodology, Investigation, Data curation, Conceptualization. **Antoine Saab:** Writing – review & editing, Software, Conceptualization. **Jihane Rahme:** Review & editing, Investigation, Data curation, Data Analysis, Investigation. **Mouin Jammal:** Review & editing, Conceptualization. **Christelle Kachouh:** Investigation. **Elizabeth Aoun:** Investigation. **Akram Redjdal:** Review & editing, Conceptualization. **Jean-Baptiste Lamy:** Review & editing, Data analysis. **Brigitte Séroussi:** Review & editing, Supervision, Methodology, Conceptualization.

## Funding statement

This research did not receive any specific grant from funding agencies in public, commercial, or not-for-profit sectors.

## Declaration of competing interest

The authors have no conflicts of interest related to the research, authorship, or publication of this article.

## Code and data availability

VIGIL Care’s rule-base and source code are not publicly available; requests for research access may be directed to the corresponding author.

## Declaration of generative AI and AI-assisted technologies in the manuscript preparation process.

During the preparation of this work, the author(s) used ChatGPT and Claude to summarize some manuscript sections and refine the linguistic formulation of the text. After using this tool, the author(s) thoroughly reviewed, verified, and edited the content to ensure factual accuracy. The author(s) take full responsibility for the final content of the published article.